\documentclass{article}
\usepackage{spconf,amsmath,amssymb,amsfonts,bm}
\usepackage{graphicx}

\usepackage{booktabs,array,multirow}
\usepackage[caption=false]{subfig}
\usepackage{balance}
\usepackage{cite}
\usepackage{url}
\usepackage{float}

\begin{document}

\ninept
\setlength{\abovedisplayskip}{2pt plus 0.5pt minus 0.5pt}
\setlength{\belowdisplayskip}{2pt plus 0.5pt minus 0.5pt}
\setlength{\abovedisplayshortskip}{1pt plus 0.5pt minus 0.5pt}
\setlength{\belowdisplayshortskip}{1.5pt plus 0.5pt minus 0.5pt}
\setlength{\jot}{1pt}

\title{MUDA-PAAL: Multi-Source Unsupervised Domain Adaptation with Prototype Aggregation and Adversarial Learning}

\name{Xuwen Zhang$^{1}$, Fuwei Zhang$^{1}$, Zijian Lu$^{1}$, Yiping Zuo$^{1}$, Chen Dai$^{1}$, Ning Gao$^{2}$, and Weibei Fan$^{1}$}
\address{$^{1}$Nanjing University of Posts and Telecommunications, Nanjing, China\\
$^{2}$Southeast University, Nanjing, China}

\maketitle

\begin{abstract}
Visual recognition systems often encounter an unlabeled target domain that differs from multiple labeled source domains. Multi-source unsupervised domain adaptation (MUDA) transfers knowledge from these sources, but many methods treat class correspondence and source relevance separately, which can align target features with wrong classes or unreliable sources. This paper proposes Multi-source Unsupervised Domain Adaptation with Prototype Aggregation and Adversarial Learning (MUDA-PAAL), a prototype-guided framework that couples the two signals through a unified source-class assignment. In Stage I, MUDA-PAAL learns one prototype set for each source and fixes these references. In Stage II, Joint Source-Class Prototype Aggregation (JSC-PA) aggregates relevant prototypes using assignment weights, while Dynamic Adversarial Learning (DAL) combines the same assignment with target confidence to weight adversarial alignment. Experiments on Office-31, Office-Caltech10, and ImageCLEF-DA achieve average accuracies of 91.1\%, 97.7\%, and 91.5\%.
\end{abstract}


\begin{figure*}[!t]
\centering
\includegraphics[width=0.96\textwidth,trim=0 0 100pt 0,clip]{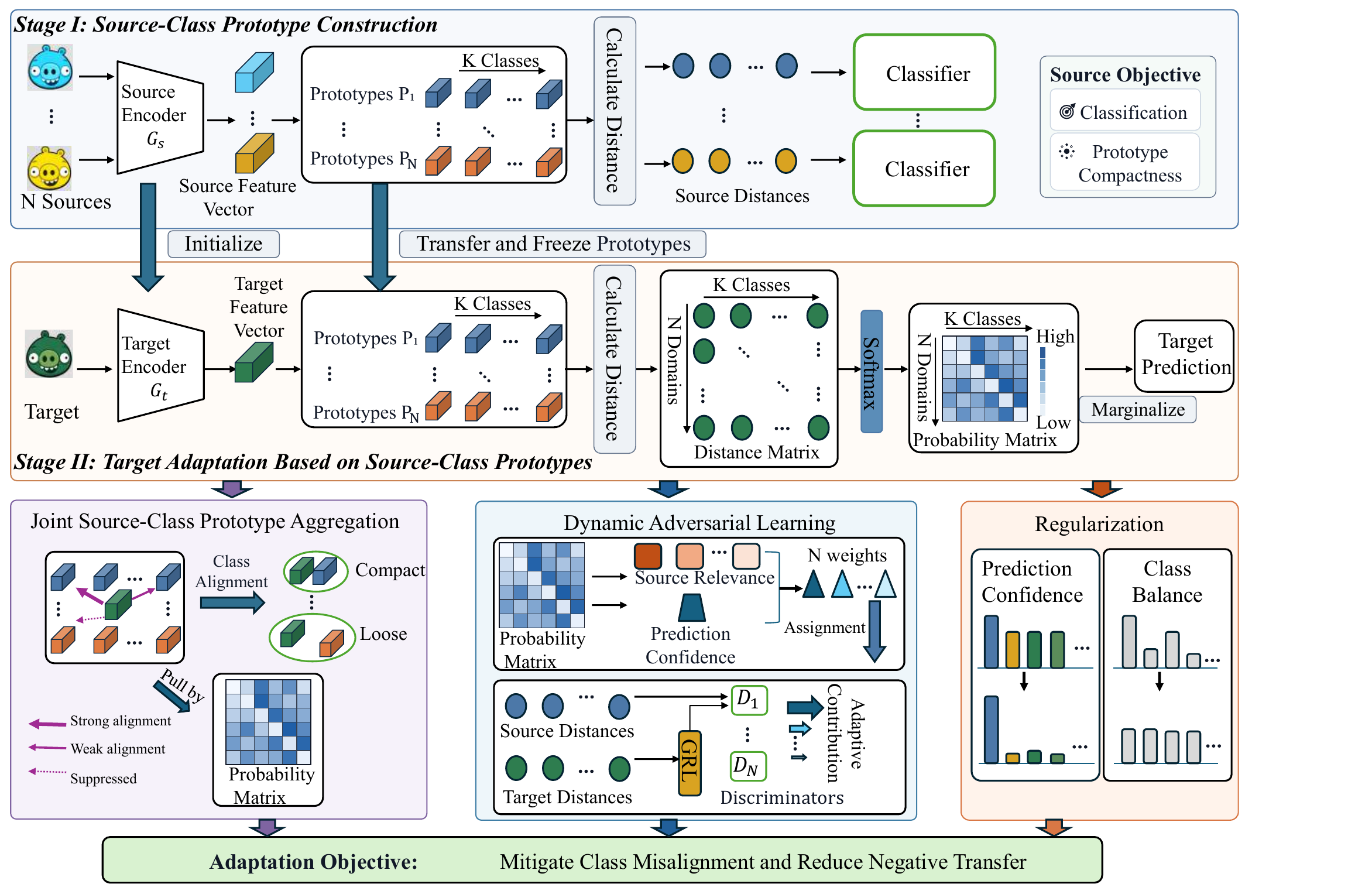}
\caption{Overall architecture of MUDA-PAAL. Stage I learns fixed source-class prototypes, and Stage II uses them for prototype aggregation and adversarial learning.}
\label{fig:framework}
\end{figure*}

\section{Introduction}

Visual recognition systems are often trained under labeled source conditions but deployed under a target condition where labels are unavailable. This setting appears when the observation process changes across acquisition devices, environments, or data collection protocols. In many practical cases, labeled data are available from several source domains rather than a single source, making Multi-source unsupervised domain adaptation (MUDA) more realistic. The key problem is therefore not only to classify an unlabeled target observation, but also to decide which source domain and which source class should provide reliable guidance. If these two decisions are not consistent, a target sample may be attracted by an incorrect class reference or aligned with an unreliable source.

Existing MUDA methods commonly build on DAN for discrepancy minimization~\cite{ref2}, D-CORAL for correlation alignment~\cite{ref22}, moment matching for multiple sources~\cite{ref6}, and dynamic distribution adaptation~\cite{ref26}. They also build on DANN for adversarial feature learning~\cite{ref1}, DCTN for multi source adversarial transfer~\cite{ref4}, MDAN for multiple source discriminators~\cite{ref5}, ADDA for adversarial target mapping~\cite{ref23}, CyCADA for cycle consistent adaptation~\cite{ref24}, adversarial learned loss~\cite{ref27}, and conditional adversarial alignment~\cite{ref3}. These studies provide useful tools for reducing distribution discrepancy and learning transferable representations across multiple domains. From the perspective of source-class evidence modeling, however, class correspondence and source relevance are often treated separately.

Relevant studies can therefore be broadly viewed from two complementary perspectives. One line focuses on alignment based on class structure. PAMDA employs prototype aggregation to guide target adaptation with class anchors~\cite{ref9}, prototype based adaptation learns class references for transfer~\cite{ref16}, and subdomain alignment exploits semantic structure through DSAN~\cite{ref29} and DJSAN~\cite{ref30}. These methods mitigate class mixing caused by marginal distribution matching, but the inferred correspondence is typically established through target predictions, pseudo-labels, or auxiliary similarity criteria, without explicitly determining which source provides reliable evidence for the corresponding class. The other line focuses on alignment across multiple sources with reliability modeling. MDAN aligns each pair formed by a source and the target with an individual discriminator~\cite{ref5}, while DCTN estimates source relations with multiple classifiers~\cite{ref4}, DCA adapts classifier relations~\cite{ref7}, MADA-AW modulates adversarial weights~\cite{ref10}, SIDA identifies source subspaces~\cite{ref8}, and distribution classifier alignment adjusts source contributions~\cite{ref11}. Although these methods alleviate negative transfer from unreliable sources, their reliability estimates are generally defined at the domain, sample, or adversarial branch level rather than being explicitly conditioned on class correspondence. Consequently, existing approaches primarily answer either which class should be aligned or which source should contribute, but do not jointly model which source provides reliable evidence for which class. This motivates a unified representation that couples source and class evidence.

To address this gap, we build a prototype-guided adaptation framework that couples class evidence and source evidence through a shared source-class assignment distribution. In Stage I, the framework constructs a prototype bank to represent the classes of each source as stable references, reducing dependence on early target pseudo-labels. In Stage II, each target feature is compared with all source-class prototypes, and the resulting distance response is normalized over sources and classes. Based on this assignment, Joint Source-Class Prototype Aggregation (JSC-PA) aggregates relevant source-class prototypes to mitigate class misalignment. Dynamic Adversarial Learning (DAL) further combines target prediction confidence with source relevance from the same assignment to reduce the influence of weak sources and uncertain target samples during adversarial alignment. Thus, prototype aggregation, reliability estimation, and final prediction are driven by the same evidence from target and prototype comparisons. The main contributions are as follows.
\begin{itemize}
\item We propose a prototype-guided MUDA framework that transfers frozen prototypes for each source class as stable references for target adaptation.
\item We design JSC-PA and DAL under a shared source-class assignment distribution. JSC-PA mitigates class misalignment without hard pseudo-label assignment, and DAL reuses the same assignment with target confidence to modulate adversarial signals.
\item Experiments achieve average accuracies of 91.1\%, 97.7\%, and 91.5\% on Office-31, Office-Caltech10, and ImageCLEF-DA, respectively, with consistent gains in ablation studies.
\end{itemize}

\section{Proposed Method}

\subsection{Overall Architecture}
As shown in Fig.~\ref{fig:framework}, MUDA-PAAL has two stages. Stage I learns \(G_s\), source classifiers, and one prototype set \(P_i=\{\bm{P}_i^k\}_{k=1}^{K}\) for each source domain. Stage II initializes \(G_t\) from \(G_s\), freezes the prototype bank, and normalizes target prototype responses for JSC-PA, DAL, regularization, and inference.

This overview fixes the notation used below. Class correspondence and source relevance are estimated from one shared response table. Prototype responses are normalized over all source-class pairs and then marginalized by class for prediction or by source for DAL, so all adaptation terms use the same Stage I prototype evidence.

\subsection{Stage I: Source-Class Prototype Construction}

Stage I constructs a prototype bank for each source. For source \(i\), let \(\mathcal{S}_i=\{(x_i^m,y_i^m)\}_{m=1}^{n_i}\), where \(N\) and \(K\) denote the numbers of sources and classes, \(x_i^m\) is the \(m\)-th input sample, and \(y_i^m\) is its label. The encoder gives \(\bm{f}_i^m=G_s(x_i^m)\). Prototype \(\bm{P}_i^k\) is a learnable feature center for class \(k\) in source \(i\), and \(\bm{P}_i^{y_i^m}\) is the class reference for \(x_i^m\). Stage I optimizes the following objective.
\begin{equation}
\mathcal{L}_{\mathrm{src}}=
\sum_{i=1}^{N}
\left(\mathcal{L}_{\mathrm{CE}}^{i}
+\lambda_{\mathrm{proto}}\frac{1}{n_i}\sum_m
\left\|\bm{f}_i^m-\bm{P}_i^{y_i^m}\right\|_2^2\right).
\end{equation}
In this objective, \(\mathcal{L}_{\mathrm{CE}}^{i}\) classifies source \(i\), while the averaged distance learns compact prototypes with \(G_s\). \(\lambda_{\mathrm{proto}}\) balances the two terms. Separate prototype sets preserve source specific class locations. After Stage I, \(G_s\) initializes \(G_t\), and all prototypes are frozen to provide stable class and source references for adaptation.

\vspace{-1mm}
\subsection{Stage II: Target Adaptation Based on Source-Class Prototypes}

For the target domain \(\mathcal{T}\), Stage II maps an unlabeled sample \(x_t^j\) to \(\bm{f}_t^j=G_t(x_t^j)\). All adaptation terms use its responses to the frozen source-class prototypes. Instead of using hard labels and separate source reliability, Stage II keeps a graded response for every source and class, recording both semantic closeness and source identity.

\subsubsection{Joint Source-Class Prototype Aggregation}
\noindent JSC-PA is the class alignment component. For source \(i\) and class \(k\), let \(d_{i,k}^{t}(x_t^j)=\|\bm{f}_t^j-\bm{P}_i^k\|_2^2\) denote the target response to prototype \(\bm{P}_i^k\). Since prototypes and target features share the same initialized feature space, MUDA-PAAL normalizes all responses over \(N\) sources and \(K\) classes into a joint assignment.
\begin{equation}
p_{i,k}(x_t^{j})=
\frac{\exp(-\gamma d_{i,k}^{t}(x_t^{j}))}
{\sum_{r=1}^{N}\sum_{c=1}^{K}\exp(-\gamma d_{r,c}^{t}(x_t^{j}))}.
\label{eq:joint-posterior}
\end{equation}
The denominator compares every source \(r\) and class \(c\) jointly, so \(p_{i,k}(x_t^j)\) weights source and class hypotheses in one distribution. The temperature \(\gamma\) controls concentration around nearby prototypes. Class and source marginals are used for prediction and DAL, respectively. Using the same evidence, JSC-PA minimizes the aggregation loss.
\begin{equation}
\mathcal{L}_{\mathrm{agg}}=
\mathbb{E}_{x_t^j\sim \mathcal{T}}\sum_{i=1}^{N}\sum_{k=1}^{K}
p_{i,k}(x_t^j)d_{i,k}^{t}(x_t^j).
\label{eq:agg-loss}
\end{equation}
Thus, source-class pairs with larger probabilities contribute more to prototype attraction, while weak pairs contribute little. Unlike hard pseudo-label assignment, this weighted attraction keeps several plausible references active and reduces early attraction to an incorrect class.

\subsubsection{Dynamic Adversarial Learning}
\noindent DAL is the adversarial alignment component. For discriminator \(D_i\), let \(\bm{d}_i^s\) and \(\bm{d}_i^t\) collect the \(K\) distances from a source or target feature to \(\{\bm{P}_i^k\}_{k=1}^{K}\). The discriminator operates on source \(i\) prototype response patterns, where each element corresponds to one class prototype. A gradient reversal layer lets \(D_i\) distinguish source and target responses while \(G_t\) receives reversed gradients.

DAL uses the source relevance \(s_i(x_t^j)\) together with a confidence gate computed from the class marginal. The confidence gate is defined as
\begin{equation}
q(x_t^j)=1-\frac{H(\bm{p}(x_t^j))}{\log K}.
\label{eq:confidence-gate}
\end{equation}
Here \(H\) is the entropy of the class marginal \(\bm{p}(x_t^j)\). The gate becomes smaller for uncertain target predictions. Using this gate, DAL assigns a source weight to each target sample.
\begin{equation}
\alpha_i(x_t^j)=q(x_t^j)s_i(x_t^j).
\label{eq:dal-weight}
\end{equation}
The weighted adversarial term then combines the discriminators by
\begin{equation}
\mathcal{L}_{\mathrm{adv}}=\sum_{i=1}^{N}\alpha_i(x_t^j)\mathcal{L}_{\mathrm{adv}}^{i}.
\label{eq:adv-loss}
\end{equation}
Here \(\mathcal{L}_{\mathrm{adv}}^{i}\) denotes the adversarial loss of the \(i\)-th discriminator. The weight is large only when the target prediction is confident and the joint evidence assigns sufficient mass to source \(i\), otherwise the adversarial signal is weakened.

\subsubsection{Regularization}
\noindent Because the target domain lacks labels, entropy minimization sharpens target predictions~\cite{ref17}, while diversity regularization prevents collapse to a few classes. Let \(p_k(x_t^j)\) be the class marginal derived from \(p_{i,k}\), and let \(\bar p_k\) denote its target batch average. The entropy term is computed on each target prediction.
\begingroup
\setlength{\abovedisplayskip}{2pt}
\setlength{\belowdisplayskip}{2pt}
\setlength{\abovedisplayshortskip}{2pt}
\setlength{\belowdisplayshortskip}{2pt}
\begin{equation}
\mathcal{L}_{\mathrm{ent}}=-\mathbb{E}_{x_t^j\sim\mathcal{T}}\sum_{k=1}^{K}p_k(x_t^j)\log p_k(x_t^j).
\label{eq:entropy-reg}
\end{equation}
The diversity term is computed from the average class probability in the current target batch.
\begin{equation}
\mathcal{L}_{\mathrm{div}}=\sum_{k=1}^{K}\bar p_k\log \bar p_k.
\label{eq:diversity-reg}
\end{equation}
\endgroup
Here \(\mathcal{L}_{\mathrm{ent}}\) penalizes uncertain predictions, while \(\mathcal{L}_{\mathrm{div}}\) discourages assigning most target samples to a few classes. Both use class probabilities derived from \(p_{i,k}\).

\subsubsection{Adaptation Objective}

Stage II combines prototype attraction, dynamic adversarial alignment, and target regularization in the final objective.
\begin{equation}
\mathcal{L}_{\mathrm{total}}
=\lambda_1\mathcal{L}_{\mathrm{agg}}
+\lambda_2\mathcal{L}_{\mathrm{adv}}
+\lambda_{\mathrm{ent}}\mathcal{L}_{\mathrm{ent}}
+\lambda_{\mathrm{div}}\mathcal{L}_{\mathrm{div}}.
\label{eq:total-objective}
\end{equation}
Here \(\lambda_1\) and \(\lambda_2\) weight prototype aggregation and DAL, while \(\lambda_{\mathrm{ent}}\) and \(\lambda_{\mathrm{div}}\) weight entropy and diversity regularization. All Stage II terms derive from \(p_{i,k}\) or its marginals, tying prototype aggregation, adversarial weighting, regularization, and prediction to the same source-class evidence.
\begin{table*}[!t]
\centering
\caption{Classification accuracy (\%) on three benchmarks, reported as mean $\pm$ std or average accuracy values.}
\label{tab:main-results}
\begingroup
\setlength{\tabcolsep}{2.0pt}
\renewcommand{\arraystretch}{0.92}
\begin{tabular*}{\textwidth}{@{\extracolsep{\fill}}llccccc@{}}
\toprule
Dataset & Method & T1 & T2 & T3 & T4 & Avg \\
\midrule
\multirow{6}{*}{Office-31}
& DAN & $99.5\pm0.1$ & $96.8\pm0.2$ & $66.7\pm0.3$ & N/A & 87.7 \\
& D-CORAL & \textbf{99.7} & 98.0 & 65.3 & N/A & 87.7 \\
& RevGrad & $99.1\pm0.1$ & $96.9\pm0.2$ & $68.2\pm0.4$ & N/A & 88.1 \\
& MDAN & $99.6\pm0.2$ & $98.7\pm0.3$ & $67.5\pm0.3$ & N/A & 88.6 \\
& PAMDA & $99.6\pm0.0$ & $97.2\pm0.1$ & $56.5\pm0.2$ & N/A & 84.4 \\
& MUDA-PAAL & $\mathbf{99.7\pm0.2}$ & $\mathbf{99.2\pm0.3}$ & $\mathbf{74.3\pm0.4}$ & N/A & \textbf{91.1} \\
\midrule
\multirow{4}{*}{Office-Caltech10}
& DAN & 89.7 & 94.8 & 99.3 & 98.2 & 95.5 \\
& PAMDA & $94.6\pm0.1$ & $95.2\pm0.1$ & $99.3\pm0.3$ & $\mathbf{100.0\pm0.0}$ & 97.3 \\
& DCA & 94.7 & 96.0 & \textbf{99.7} & 99.1 & 97.4 \\
& MUDA-PAAL & $\mathbf{95.4\pm0.1}$ & $\mathbf{96.3\pm0.2}$ & $99.3\pm0.1$ & $99.6\pm0.3$ & \textbf{97.7} \\
\midrule
\multirow{7}{*}{ImageCLEF-DA}
& DAN & 77.6 & 93.3 & 92.2 & N/A & 87.7 \\
& D-CORAL & 77.1 & 93.6 & 91.7 & N/A & 87.5 \\
& RevGrad & 77.9 & 93.7 & 91.8 & N/A & 87.8 \\
& MDAN & $77.9\pm0.4$ & $93.3\pm0.2$ & $91.0\pm0.3$ & N/A & 87.4 \\
& DCA & 78.9 & 96.2 & 93.9 & N/A & 89.7 \\
& MADA-AW & $79.6\pm0.3$ & $97.7\pm0.3$ & $94.2\pm0.2$ & N/A & 90.5 \\
& MUDA-PAAL & $\mathbf{81.5\pm0.1}$ & $\mathbf{98.5\pm0.2}$ & $\mathbf{94.6\pm0.2}$ & N/A & \textbf{91.5} \\
\bottomrule
\end{tabular*}
\endgroup
\end{table*}
\vspace{1mm}
\section{Experiments}

\subsection{Experimental Setup}

We evaluate on Office-31~\cite{ref18}, ImageCLEF-DA~\cite{ref20}, and Office-Caltech10~\cite{ref19}, using ResNet-50~\cite{ref21} pretrained on ImageNet. In Table~\ref{tab:main-results}, T1--T3 denote \(\to D,\to W,\to A\) for Office-31 and \(\to P,\to C,\to I\) for ImageCLEF-DA, while T1--T4 denote \(\to C,\to A,\to W,\to D\) for Office-Caltech10. SGD uses momentum 0.9, weight decay \(5\times10^{-4}\), and batch size 32. We set \(\gamma=10.0\), \(\lambda_{\mathrm{proto}}=0.1\), \(\lambda_1=2.0\), \(\lambda_2=1.0\), \(\lambda_{\mathrm{ent}}=0.5\), and \(\lambda_{\mathrm{div}}=1.5\) in all experiments. We compare with representative baselines that match the discussion above, including discrepancy based DAN~\cite{ref2} and D-CORAL~\cite{ref22}, adversarial RevGrad~\cite{ref1}, PAMDA based on class structure~\cite{ref9}, and MUDA methods with reliability modeling MDAN~\cite{ref5}, DCA~\cite{ref7}, and MADA-AW~\cite{ref10}.

\subsection{Comparative Results and Analysis}

Table~\ref{tab:main-results} reports classification accuracy on the target tasks and the corresponding average accuracy. On Office-31, MUDA-PAAL reaches 91.1\% and improves over the strongest listed baseline, MDAN, by 2.5 percentage points. The largest gain appears on the third target, where accuracy increases from 68.2\% for RevGrad and 67.5\% for MDAN to 74.3\%. This target therefore contributes most to the average improvement.

On Office-Caltech10, MUDA-PAAL achieves 97.7\% average accuracy over four targets, compared with 97.4\% for DCA and 97.3\% for PAMDA. DCA and PAMDA remain competitive on individual targets, while MUDA-PAAL obtains the best average accuracy. This shows that the proposed coupling does not only improve a single transfer direction, but also maintains strong performance across targets with different source combinations.

On ImageCLEF-DA, MUDA-PAAL reaches 91.5\% and improves over MADA-AW by 1.0 percentage point. The improvement is observed on all three target tasks, with gains of 1.9, 0.8, and 0.4 percentage points over MADA-AW. This suggests that the average gain is not caused by one isolated target, but comes from more stable target recognition across the benchmark.

\begin{table}[!t]
\centering
\caption{Ablation results on Office-Caltech10 (\%).}
\label{tab:ablation}
\begingroup
\setlength{\tabcolsep}{0.8pt}
\renewcommand{\arraystretch}{0.92}
\begin{tabular*}{\columnwidth}{@{\extracolsep{\fill}}lccccc@{}}
\toprule
Setting & T1 & T2 & T3 & T4 & Avg \\
\midrule
Stage I only & 87.8 & 94.0 & 98.3 & 99.0 & 94.8 \\
w/o JSC-PA & 93.5 & 95.9 & 99.0 & 94.9 & 95.8 \\
w/o DAL & 94.5 & 95.9 & 99.1 & 99.4 & 97.2 \\
w/o regularization & collapse & 95.6 & 99.2 & 99.3 & N/A \\
w/o JSC-PA \& DAL & 94.5 & 95.7 & 98.7 & 94.7 & 95.9 \\
MUDA-PAAL & \textbf{95.4} & \textbf{96.3} & \textbf{99.3} & \textbf{99.6} & \textbf{97.7} \\
\bottomrule
\end{tabular*}
\endgroup
\end{table}

Table~\ref{tab:ablation} reports component ablation results using the same Office-Caltech10 target tasks as Table~\ref{tab:main-results}. Stage I alone reaches 94.8\% on average, confirming that prototypes for each source provide useful references but are insufficient without target adaptation. The full model improves this setting by 2.9 percentage points and raises T1 from 87.8\% to 95.4\%, which shows the effect of adding target adaptation after prototype construction. Removing JSC-PA lowers the average accuracy from 97.7\% to 95.8\%, with the largest drop on T4 from 99.6\% to 94.9\%, showing that prototype aggregation is the main driver of target alignment in this ablation. Removing DAL gives 97.2\%, a smaller decrease of 0.5 percentage point, so the adversarial component contributes an additional gain under the same setting. Removing both JSC-PA and DAL reduces the average to 95.9\%, close to the w/o JSC-PA case, which further reflects the larger contribution of prototype aggregation. Removing regularization causes collapse on T1, while T2--T4 remain at 95.6\%, 99.2\%, and 99.3\%, showing that the target prediction distribution still needs explicit stabilization and that the failure is concentrated on one transfer direction rather than all targets.

\begin{figure}[!t]
\centering
\captionsetup{aboveskip=2pt,belowskip=0pt}
\vspace{-1mm}
\subfloat[$\lambda_1$]{\includegraphics[width=0.42\columnwidth]{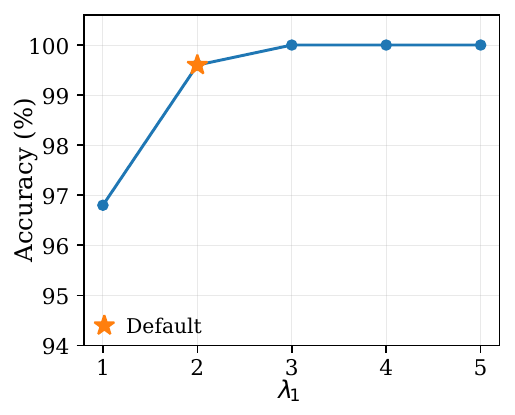}}\hspace{1mm}
\subfloat[$\lambda_2$]{\includegraphics[width=0.42\columnwidth]{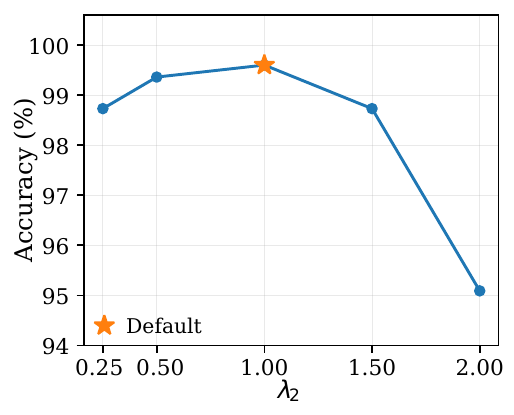}}\\[-3mm]
\subfloat[$\lambda_{\mathrm{ent}}$]{\includegraphics[width=0.42\columnwidth]{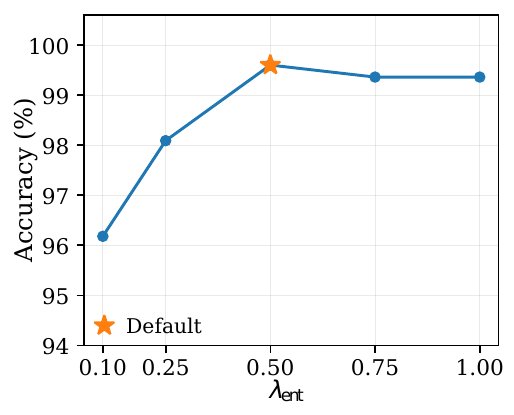}}\hspace{1mm}
\subfloat[$\lambda_{\mathrm{div}}$]{\includegraphics[width=0.42\columnwidth]{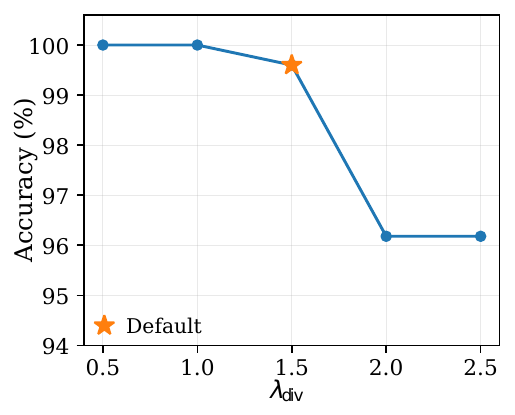}}
\vspace{-1mm}
\caption{Parameter scan on Office-Caltech10.}
\label{fig:parameter-scan}
\end{figure}

Fig.~\ref{fig:parameter-scan} further presents parameter scans on Office-Caltech10 as supplementary experimental observations. The default settings stay in high accuracy regions for prototype aggregation and entropy regularization, while accuracy drops when DAL or class diversity is weighted too strongly. In the \(\lambda_1\) and \(\lambda_{\mathrm{ent}}\) scans, the selected values lie within a relatively stable region rather than at an isolated point. In the \(\lambda_2\) and \(\lambda_{\mathrm{div}}\) scans, larger weights correspond to lower accuracy, so these two terms require more conservative weighting. The scan therefore indicates that moderate prototype attraction and entropy minimization are stable around the selected values, whereas overly strong adversarial weighting or diversity regularization can hurt target accuracy. This behavior is consistent with the ablation trend in Table~\ref{tab:ablation}, where target adaptation benefits from prototype aggregation and adversarial alignment but the weights should not force excessive alignment or class balancing. These curves are used only as sensitivity analysis rather than a separate effectiveness proof, showing that adversarial alignment should be selective and diversity regularization should prevent collapse without forcing artificial class balance.

\vspace{1mm}
\section{Conclusion and Future Work}

This paper presented MUDA-PAAL for MUDA by combining fixed source-class prototypes from Stage I with Stage II adaptation based on a shared source-class assignment distribution. JSC-PA uses this assignment for prototype aggregation, and DAL reuses it with target confidence to weight adversarial signals. Experiments and ablations show improved average accuracy, while parameter scans indicate stable behavior near the default weights. Future work will study prototype refinement and partial, open set, or category shift MUDA.

\clearpage
\raggedbottom
\begingroup
\scriptsize
\setlength{\itemsep}{-1pt}
\setlength{\parsep}{0pt}
\setlength{\parskip}{0pt}

\endgroup

\end{document}